%% file: main.tex
\documentclass{article} % For LaTeX2e
\usepackage{iclr2027_conference,times}

\input{math_commands.tex}

\usepackage{hyperref}
\usepackage{url}
\usepackage{booktabs}
\usepackage{graphicx}
\usepackage{colortbl}

\usepackage{wrapfig}
\usepackage{adjustbox}
\usepackage{xcolor}
\definecolor{rankfirstbg}{HTML}{FFF1C7}   % Light gold
\definecolor{ranksecondbg}{HTML}{E9EDF2}  % Light silver
\definecolor{rankthirdbg}{HTML}{F4E1D2}   % Light bronze

\newcommand{\rankfirst}[1]{\cellcolor{rankfirstbg}\textbf{#1}}
\newcommand{\ranksecond}[1]{\cellcolor{ranksecondbg}#1}
\newcommand{\rankthird}[1]{\cellcolor{rankthirdbg}#1}
\definecolor{durationgray}{gray}{0.92}

\DeclareRobustCommand{\ranklegend}[2]{%
  \begingroup
  \setlength{\fboxsep}{1.2pt}%
  \colorbox{#1}{\vphantom{Ag}#2}%
  \endgroup
}

\colorlet{rebuttalcolor}{blue}

\usepackage{xcolor,amsmath}
\usepackage{algorithm}
\usepackage{algpseudocode}

\definecolor{rankfirstbg}{HTML}{FFF1C7}

\definecolor{ranksecondbg}{HTML}{E3E8EE}

\definecolor{rankthirdbg}{HTML}{F7EFE8}

\newcommand{\sinkctx}[1]{#1}
\newcommand{\memoryctx}[1]{#1}
\newcommand{\recentctx}[1]{#1}
\newcommand{\methodvenue}[2]{#1\,{\scriptsize (#2)}}

\title{ARMem: Autoregressive Latent Memory for Streaming Video Generation}

\author{
Ruoyu Wang$^{1}$\thanks{Equal contribution.},
\enspace
Qingdong He$^{2}$\footnotemark[1],
\enspace
Xu Peng$^{2}$,
\enspace
Yu Wu$^{1}$,
\enspace
Yabiao Wang$^{2}$\thanks{Corresponding author.} \\[6pt]
$^{1}$School of Computer Science, Wuhan University \\
$^{2}$Youtu Lab, Tencent \\[3pt]
\texttt{\{wangruoyu,wuyucs\}@whu.edu.cn} \\
\texttt{\{yingcaihe,ppxupeng,caseywang\}@tencent.com}
}

\iclrfinalcopy

\begin{document}

\maketitle

\input{sec/0_abstract_v1}

\input{sec/1_intro_v3}

\input{sec/2_related_work_v2}

\input{sec/3_method}

\input{sec/4_experiment}

\input{sec/5_conclusion}

% \clearpage

\subsection*{AI use statement}
In this work, we used generative AI tools for code development, literature review, and writing refinement. All AI-assisted content was reviewed and verified by the authors. We take responsibility for the final content of this work, including text, claims or artifacts produced with the aid of generative AI.

\subsection*{Reproducibility statement}
A comprehensive description of the implementation is provided in Section 4.1 and Appendix~\ref{sec:sup_implementation}. The source code and additional comparison videos are included in the supplementary material.

\bibliography{iclr2027_conference}
\bibliographystyle{iclr2027_conference}

\appendix

\input{sec/appendix}

\end{document}

%% file: math_commands.tex
\usepackage{amsmath,amsfonts,bm}

\def\eqref#1{equation~\ref{#1}}
\def\1{\bm{1}}

\DeclareMathAlphabet{\mathsfit}{\encodingdefault}{\sfdefault}{m}{sl}
\SetMathAlphabet{\mathsfit}{bold}{\encodingdefault}{\sfdefault}{bx}{n}

%% file: sec/0_abstract_v1.tex
\begin{figure}[h]
  \centering
  \includegraphics[width=\linewidth]{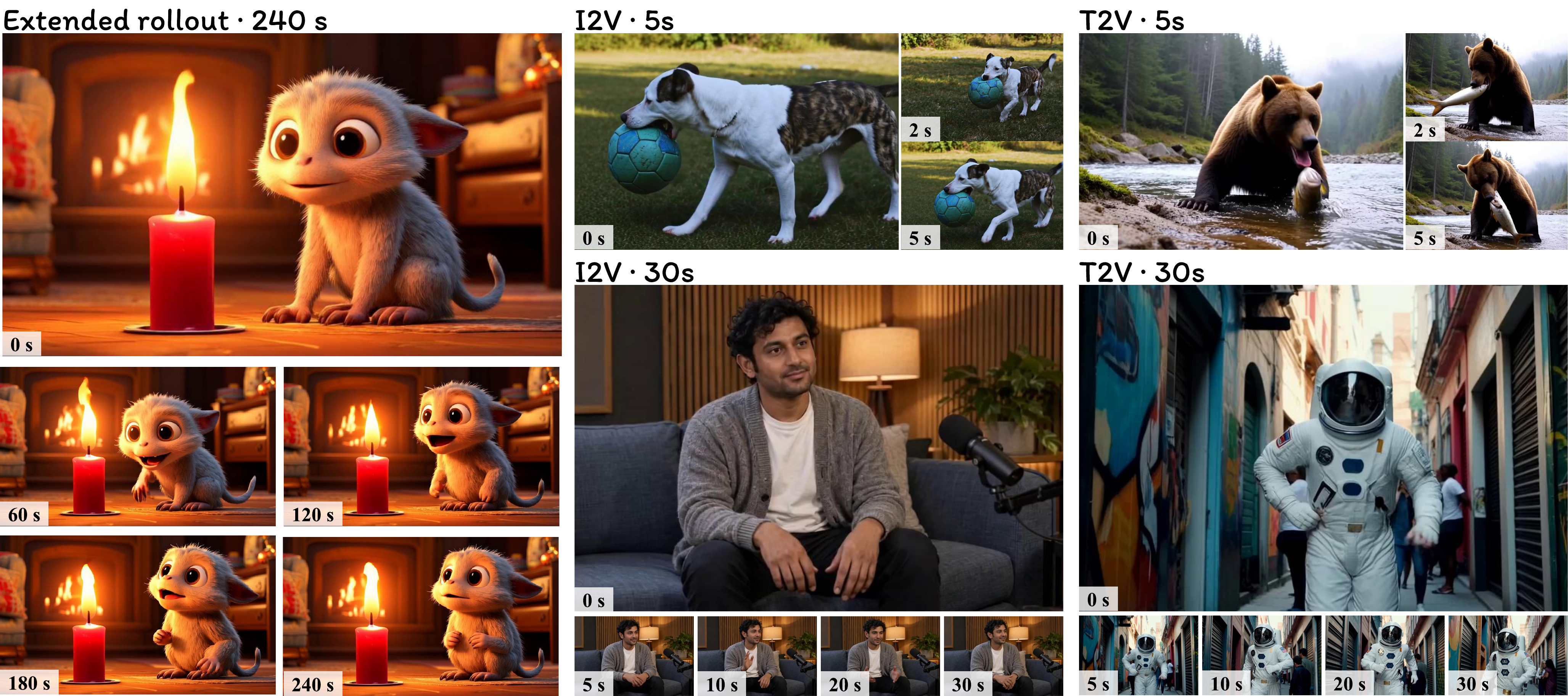}
    \caption{Video generation with ARMem. We showcase 5- and 30-second text-to-video (T2V) and image-to-video (I2V) generation, together with an extended 240-second autoregressive rollout.}
  \label{fig:task}
  % \vspace{-3mm}
\end{figure}

\begin{abstract}

Long-horizon autoregressive (AR) video generation requires compact memory that preserves persistent information while adapting to evolving content. 
Existing methods typically preserve history through post-hoc selection or compression of previously generated visual representations and reuse them as static context. While effective for preserving past information, these static memories cannot adapt to evolving video dynamics and may lead to quality degradation during long rollouts. In this work, we introduce \textbf{ARMem}, an autoregressive memory paradigm that extends AR modeling from video generation to memory evolution. Specifically, memory is represented as compact latent tokens that are jointly denoised with video tokens in a shared diffusion transformer. At each step, the previous memory state guides video synthesis, while newly generated content is incorporated into the next memory state to support subsequent generation.
To mitigate optimization conflicts between video generation and memory evolution, we introduce Dual-LoRA Self-Attention, which decouples their parameter adaptations. We further introduce a Historical Readout Task that explicitly supervises the evolving memory to retain future-useful information, such as subject identity. Extensive experiments on LTX and Wan demonstrate improved short-video quality and long-horizon performance under bounded memory constraints. The code is available at \url{https://github.com/wangruoyu02/ARMem}.

\end{abstract}

%% file: sec/1_intro_v3.tex
\section{Introduction}
\label{sec:introduction}

\begin{figure}[t]
  \centering
  \includegraphics[width=\linewidth]{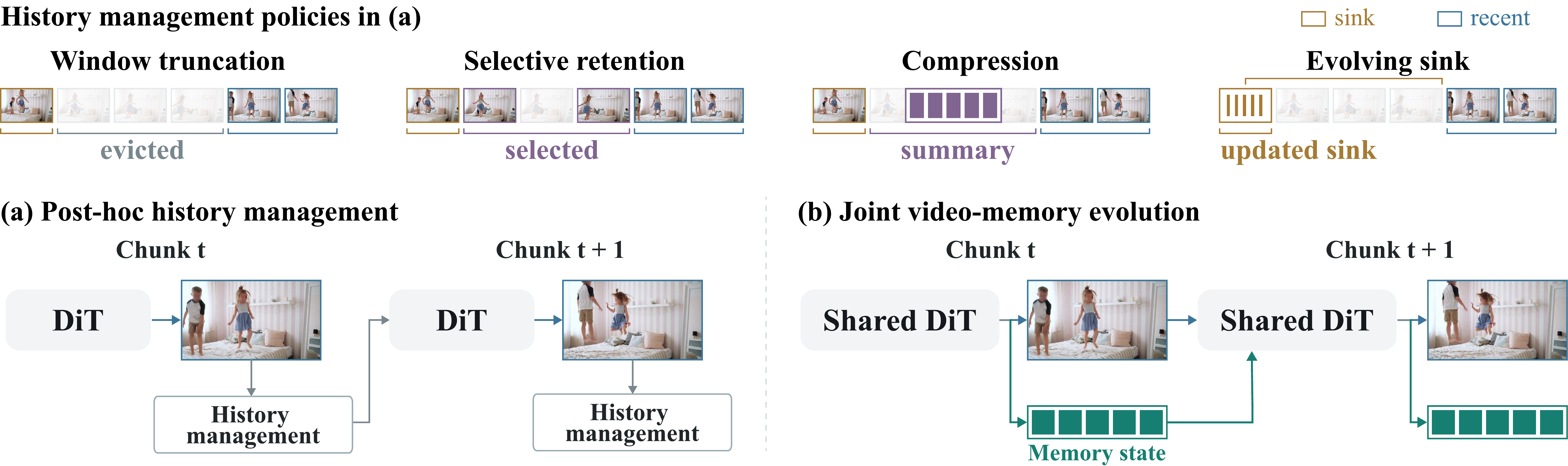}
    \caption{Comparison of memory mechanisms. Top: existing policies for managing history in (a), which select, compress, or aggregate previously generated visual representations for reuse. (a) Post-hoc historical context management, where generation and memory update are separate. (b) Our joint video-memory evolution, where video and memory tokens are jointly generated and carried forward.}
  \label{fig:memory-teaser}
\end{figure}

Bidirectional video diffusion models~\citep{wan2025wan,hacohen2026ltx2} excel at generating visually compelling short video clips. Autoregressive (AR) video diffusion models~\citep{chen2025skyreels,teng2025magi,yin2025slow-causvid,huang2026selfforcing} extend this progress toward long-horizon streaming generation, continually producing new content conditioned on the past. A central challenge is to maintain long-range consistency while sustaining natural motion and scene progression. This requires memory that preserves persistent information and integrates new content.

Existing methods maintain memory through explicit reuse of previously generated visual representations, using selection~\citep{ji2025memflow,yi2025deepforcing,zhao2026relaxforcing}, compression~\citep{zhu2025memorize-MAG,bian2026echoinfinity,jiang2026lovic}, or aggregation~\citep{lu2026rewardforcing,kim2026memrope} to construct the context from historical frames.
However, such reuse may encourage the model to reproduce earlier content, limiting scene progression and leading to quality degradation over long rollouts.
As illustrated in Fig.~\ref{fig:memory-teaser}~(a), these methods follow a post-hoc design: the generator produces video, while a separate, often heuristic history-management policy determines what information to carry forward. \textit{We take a different view of memory and ask: can the model learn to evolve its memory autoregressively as it generates the video?}

Building on this insight, we introduce \textbf{ARMem}, which models video generation and memory evolution as a joint autoregressive process (Fig.~\ref{fig:memory-teaser}~(b)). At its core, ARMem represents memory as a compact set of latent tokens jointly denoised with video tokens in a shared diffusion transformer (DiT). At each autoregressive step, video generation reads the previous memory, while the next memory state integrates the previous state with the newly generated content. The updated memory is then carried forward to support subsequent generation. Memory transitions are thus learned within the video generator itself, without a separate update network or post-hoc history retention.

Jointly optimizing video generation and memory evolution with fully shared parameters can introduce competing gradients between immediate generation quality and long-term memory preservation. We therefore introduce Dual-LoRA Self-Attention to provide task-specific parameter adaptations while preserving interaction within a shared backbone. 
Furthermore, the generation objective trains memory to support video synthesis, but does not explicitly specify what information should survive successive updates. We therefore propose a Historical Readout Task that requires the model to reconstruct historical information, such as subject identity, conditioned on the evolving memory, directly supervising what memory should preserve.
% Furthermore, the future usefulness of memory cannot be fully learned from the generation objective alone. Information that is critical for long-horizon consistency may not directly affect the current video chunk prediction, yet should remain recoverable for future generation. We therefore introduce a Historical Readout Task that explicitly supervises what information should be preserved in the evolving memory state, such as subject identity.

We implement ARMem on Wan~\citep{wan2025wan} and LTX~\citep{hacohen2026ltx2}, with experiments covering text-to-video and image-to-video generation. As shown in Fig.~\ref{fig:task}, we support both short-video synthesis and extended autoregressive rollouts reaching 240 seconds. Extensive experiments across multiple tasks and horizons demonstrate that our method delivers stronger visual quality and temporal consistency under a bounded memory budget. 
% Our contributions can be summarized as follows:

In summary, our contributions are as follows:
\begin{itemize}
    \item  We introduce ARMem, which unifies video synthesis and memory evolution in a joint autoregressive process, without a separate post-hoc memory-update stage.
    \item We design Dual-LoRA Self-Attention to preserve interactions between video generation and memory evolution while mitigating optimization conflicts, and a Historical Readout Task to explicitly supervise long-term identity retention.
    \item Extensive experiments on Wan and LTX demonstrate improved visual quality and long-horizon consistency across text-to-video and image-to-video generation. 
\end{itemize}

%% file: sec/2_related_work_v2.tex
\section{Related Work}
\label{sec:related-work}
\begin{figure}[t]
  \centering
  \includegraphics[width=\linewidth]{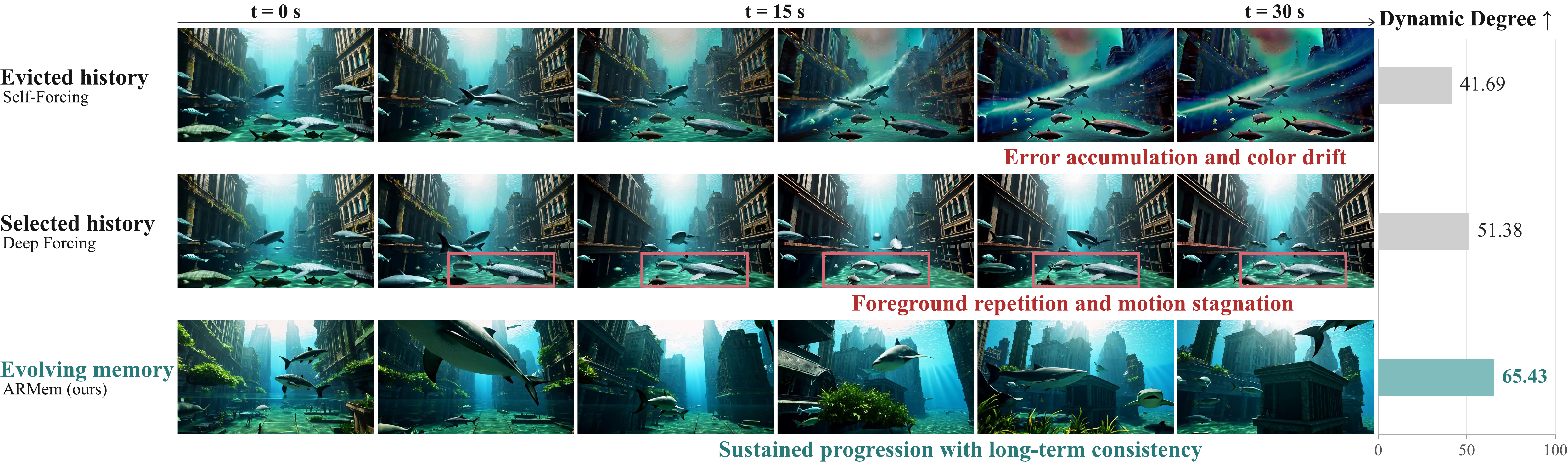}
  \caption{Evicting history risks visual drift, while reusing selected history can lead to repetition and motion stagnation. ARMem evolves memory alongside video generation, preserving long-term consistency while sustaining content progression.}
  \label{fig:motivation}
\end{figure}
\subsection{Autoregressive Video Diffusion}

Bidirectional video diffusion models~\citep{hacohen2024ltx,yang2025cogvideox,wan2025wan,hacohen2026ltx2} achieve strong generation quality through joint spatio-temporal modeling, but require full-sequence access and substantial computation. Recent work converts these models into causal autoregressive generators with few-step distillation, enabling efficient chunk-wise synthesis~\citep{yin2025slow-causvid,huang2026selfforcing,liu2026rollingforcing}. 
A representative work, Self-Forcing~\citep{huang2026selfforcing}, trains on self-generated rollouts to reduce the mismatch between training and inference. Subsequent methods~\citep{zhu2026causalforcing,cui2026-selfforcing-plusplus,zhao2026causalforcingplusplus,zhuang2026self-SGF} further refine this training paradigm and improve generation quality.

\subsection{Memory for Long-Horizon Generation}

Long-horizon autoregressive generation typically uses persistent initial sinks and a sliding window of recent frames~\citep{yang2025longlive}. To preserve important long-range history between them, selection-based methods retain a subset of historical frames based on hand-crafted rules~\citep{ji2025memflow,chen2026contextforcing,yi2025deepforcing,zhao2026relaxforcing,yang2026anchorforcing}, while compression-based methods summarize history into compact representations~\citep{zhu2025memorize-MAG,jiang2026lovic,bian2026echoinfinity}. However, reusing static historical representations may not adequately reflect changes in video content as generation progresses. Recent work shifts from memory retention to memory evolving through EMA-based updates~\citep{lu2026rewardforcing,kim2026memrope}, dynamic sink retrieval~\citep{ye2026dysink}, and recurrent latent anchors~\citep{dalva2026adastate}. Building on this direction, we introduce autoregressive memory that evolves jointly with video content, unifying memory evolution and video generation within a single diffusion transformer.

%% file: sec/3_method.tex
\section{Method}
\label{sec:method}

\subsection{Problem Formulation}

\begin{figure}[t]
  \centering
  \includegraphics[width=\linewidth]{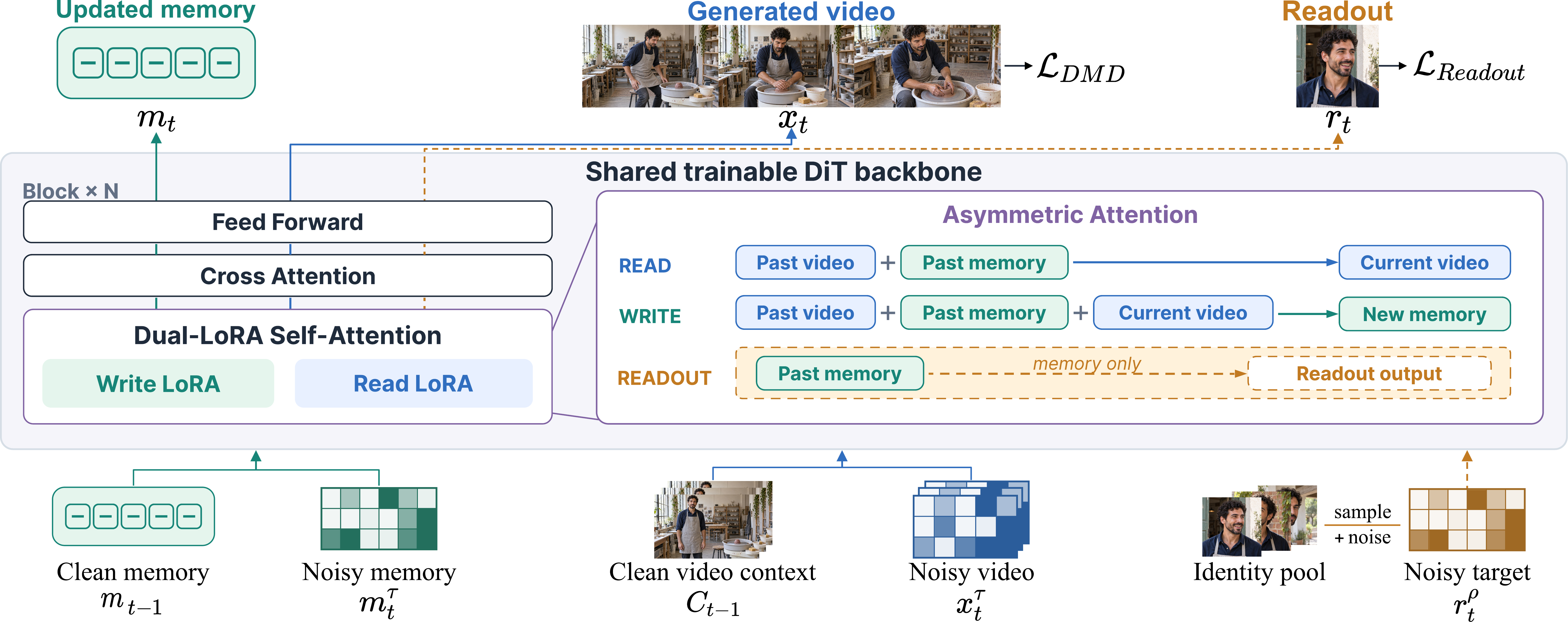}
  \caption{Overview of the proposed framework for joint autoregressive video generation and recurrent latent memory updating. 
  We employ Dual-LoRA Self-Attention across token groups, enabling interactions between memory reading (video generation) and memory writing while mitigating gradient conflicts.
  The Historical Readout Task reconstructs identity targets from memory alone, providing explicit supervision for long-term identity retention.
  }
  \label{fig:method-pipeline}
\end{figure}

Autoregressive video diffusion models generate videos chunk by chunk, where each future chunk is conditioned on previously generated content. A chunk may
contain one or more frames and serves as the basic autoregressive unit. Let $x_t$ denote the clean latent of the $t$-th video chunk and $x_t^\tau$ denote its noisy latent at diffusion timestep $\tau$. Omitting text or image conditioning for simplicity, conventional autoregressive generation can be formulated as:
\begin{equation}
\hat x_t=G_\theta(x_t^\tau,\tau ;  C_{t-1}),
\end{equation}
where $C_{t-1}=\{\hat x_0,\dots,\hat x_{t-1}\}$ denotes the generated video chunks.

As the generation horizon grows, conditioning on the full history becomes increasingly costly. Existing methods commonly structure the historical context as:
\begin{equation}
C_{t-1}
=
[
\underbrace{X_{\mathrm{sink}}}_{\text{persistent sink}};
\underbrace{X_{\mathrm{hist}}}_{\text{managed history}};
\underbrace{X_{\mathrm{recent}}}_{\text{recent window}}
].
\end{equation}
The initial-frame sink offers a stable visual anchor, and the recent window supports continuity across adjacent segments. Beyond these, long video generation needs to maintain long-term history within a limited memory. The management of \(X_{\mathrm{hist}}\) is mostly heuristic, using hand-crafted rules to select, compress, or rearrange past visual representations post-hoc. As Fig.~\ref{fig:motivation} shows, this can lead to repetitive content, restrict scene progression, and worsen error accumulation.

To address these limitations, we present \textit{ARMem}, an extension of autoregressive modeling from video generation to memory evolution. Instead of post-hoc management of historical information from old frames, ARMem introduces a compact recurrent
latent memory state \(m_t\), which is recursively updated and carried forward across chunks. At each autoregressive step, a shared diffusion transformer jointly denoises the current noisy video chunk and the live memory latent:
\begin{equation}
(\hat x_t,\hat m_t)
=
G_\theta(
x_t^\tau, m_t^\tau, \tau;
C_{t-1},m_{t-1}
),
\end{equation}
where \(m_{t-1}\) is the previous memory state, \(m_t^\tau\) represents noisy live
version at timestep \(\tau\), and \(\hat m_t\) is the denoised output. The
explicit context is reduced to \(C_{t-1}=[X_{\mathrm{sink}};X_{\mathrm{recent}}]\).
After denoising, $\hat x_t$ is appended to the video stream and updates the recent context window, while $\hat m_t$ replaces $m_{t-1}$ as the memory state for the next generation step. This integrates video generation and memory evolution into a single autoregressive process.

\subsection{Joint Denoising with Asymmetric Attention}
\label{sec:joint_denoising}

As illustrated in Fig.~\ref{fig:method-pipeline}, ARMem realizes joint video
generation and memory updating within a shared diffusion transformer (DiT). We
describe its unified token interface and the asymmetric attention constraints
that govern information exchange.

\paragraph{Unified token interface.} 
We propose a unified token interface consisting of video, memory, and optional readout tokens. At each denoising step, these are represented as:
\[
x_t^\tau\in\mathbb{R}^{N_v\times d},\quad
m_t^\tau\in\mathbb{R}^{N_m\times d},\quad
r_t^\rho\in\mathbb{R}^{N_r\times d},
\]
respectively, where \(N_v\), \(N_m\), and \(N_r\) are the token counts and \(d\) is the shared embedding dimension. The video and memory tokens share timestep \(\tau\), while readout tokens use a separately sampled timestep \(\rho\) and are included only during training. During training, the clean conditions and noisy inputs are packed into a single sequence:
\begin{equation}
    Z_t^{\tau,\rho}
    =
    [
        m_{t-1};
        m_t^\tau;
        C_{t-1};
        x_t^\tau;
        r_t^\rho
    ].
\end{equation}
New video and live memory latents are initialized from independent Gaussian noise at the start of each chunk. Readout tokens are constructed by adding noise to a ground-truth reconstruction target at timestep \(\rho\), supervising what information should be retained in memory as detailed in Section~\ref{sec:readout_supervision}.

\paragraph{Asymmetric attention.}
We employ an asymmetric attention mask to manage information flow between token groups. Current video queries attend to the retained visual context and the previous memory state, allowing generation to use both explicit visual references and accumulated historical information. Live memory queries also consider current noisy video tokens, allowing memory updates to include new content. Conversely, live video queries cannot access live memory tokens, preventing circular dependencies between video generation and memory writing. For readout queries, they attend only to the previous memory state, ensuring that historical reconstruction relies solely on the stored memory and avoiding information leakage from current video tokens.

\subsection{Decoupled Memory Read–Write Learning}
Video generation and memory updating impose different functional requirements on the shared DiT. Memory reading retrieves past information for current video chunks, while memory writing integrates new content and maintains long-term information. Optimizing both simultaneously with shared parameters may cause interference, hindering effective memory retrieval and state evolution.

\paragraph{Dual-LoRA self-attention.}
To address this issue, we introduce separate LoRA~\citep{hu2021lora} adapters for memory reading and writing within the self-attention layers:
\begin{equation}
W_r=W+\Delta W_r,\quad
W_w=W+\Delta W_w ,
\end{equation}
where $\Delta W_r$ adapts memory reading and $\Delta W_w$ adapts memory writing. This allows the two roles to specialize while retaining a shared DiT backbone.

For generation supervision, we optimize the autoregressive rollout with Distribution Matching Distillation (DMD)~\citep{yin2024improved-dmd2}.
Given a self-generated video $\tilde{x}=G_\theta(\epsilon)$, the DMD gradient is estimated by the difference between the teacher and fake scores:
\begin{equation}
\nabla_\theta \mathcal{L}_{\mathrm{DMD}}
\approx
-\mathbb{E}_{\tau,\epsilon}
\left[
\left(
s_{\mathrm{real}}(\tilde{x}_\tau,\tau)
-
s_{\mathrm{fake}}(\tilde{x}_\tau,\tau)
\right)
\frac{\partial \tilde{x}}{\partial \theta}
\right],
\end{equation}

Since the updated memory state $m_t$ is used by subsequent chunks, its usefulness for generation must be learned through future outputs. This necessitates propagating gradients from later video-generation losses back through earlier memory updates to train memory writing. We achieve this by adapting the two-pass training scheme of Self Gradient Forcing~\citep{zhuang2026self-SGF}, which restores context-writing gradients blocked by detached historical KV caches in Self Forcing~\citep{huang2026selfforcing}. The first pass performs a no-gradient autoregressive rollout and records the generated context and noisy video and memory inputs at a sampled denoising exit step. To accommodate recurrent memory, we replace SGF's parallel second-pass reconstruction with sequential replay, passing each recomputed memory state to the next chunk without detaching it. Consequently, subsequent video-generation losses can propagate through earlier memory updates and train the write LoRA. Appendix~\ref{sec:sup_implementation}
provides pseudocode and the adapter-routing details.

\subsection{Historical Readout Supervision}
\label{sec:readout_supervision}

% Continual memory updates must incorporate new content while preserving persistent information. 
Generation supervision encourages memory to support future video synthesis, but does not directly specify which information should remain recoverable after repeated updates. We therefore introduce historical readout supervision to encourage the retention of persistent information. Through the unified token interface, readout tokens reconstruct selected targets using the previous memory state as their only source of historical conditioning. The reconstruction targets thus specify what information the evolving memory is encouraged to preserve.

Inspired by Memento~\citep{wei2026memento}, we instantiate this supervision through identity reconstruction. Using ConsisID~\citep{yuan2025identity-consisid} data, we construct identity pools containing multiple crops of the same subject across different poses and viewpoints. For each training sequence, we condition the model on a ground-truth frame and perform an autoregressive self-rollout.
At subsequent chunks, we sample crops from the corresponding identity pool as reconstruction targets and add noise at timestep $\rho$ to obtain readout tokens $r_t^\rho$. The shared DiT denoises these tokens conditioned on the carried memory state $m_{t-1}$.
Formally,
\begin{equation}
\mathcal{L}_{\mathrm{readout}}
=
\mathbb{E}_{r_t,\rho,\epsilon}
\left[
\left\| r_t - \hat r_t(m_{t-1}, r_t^\rho, \rho) \right\|_2^2
\right],
\end{equation}
where \(r_t\) denotes the clean reconstruction target and
\(\hat r_t\) the model prediction. The overall training objective is
\begin{equation}
\mathcal{L} = \mathcal{L}_{\mathrm{DMD}} + \lambda \mathcal{L}_{\mathrm{readout}},
\end{equation}
where \(\lambda\) controls its contribution. Reconstructing the same subject from successive memory states encourages identity information to remain recoverable as memory evolves.

%% file: sec/4_experiment.tex
\begin{figure}[t]
  \centering
  \includegraphics[width=\linewidth]{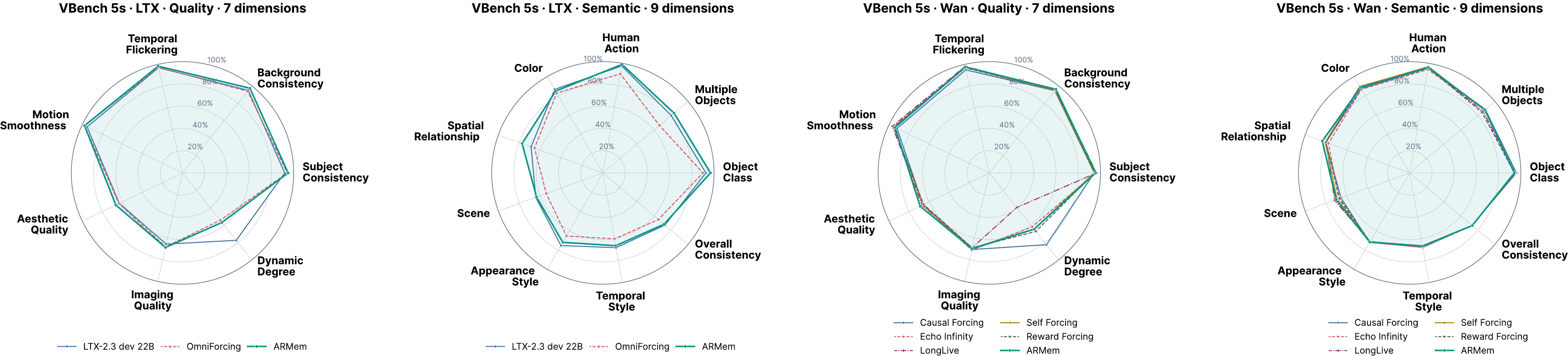}
  \vspace{-7mm}
  \caption{Per-dimension VBench results on 5-second text-to-video generation. From left to right, the radar plots show seven quality dimensions and nine semantic dimensions for the LTX-based and Wan-based baselines, respectively.}
  \vspace{-3mm}
  \label{fig:sup-vbench-radar}
\end{figure}

\begin{table}[t]
  \caption{VBench results for 5-second text-to-video generation.
  The comparison includes representative open-source models.
  $\times 2$ accounts for classifier-free guidance (CFG).}
  \label{tab:vbench-5s}
  \centering
  \small
  \setlength{\tabcolsep}{5pt}

  \begin{tabular*}{\linewidth}{@{\extracolsep{\fill}}llcrrr@{}}
    \toprule
    Method & Generation & NFE $\downarrow$
      & Total $\uparrow$ & Quality $\uparrow$ & Semantic $\uparrow$ \\
    \midrule

    \multicolumn{3}{@{}l}{\textbf{Wan-based}}
      & \multicolumn{3}{r@{}}{Resolution: $832 \times 480$} \\
    \addlinespace[2pt]

    Wan2.1 & Bidirectional & $50{\times}2$
      & 84.36 & 85.17 & 81.12 \\
    \methodvenue{Self-Forcing}{NeurIPS'25} & Causal AR & 4
      & 83.84 & 84.53 & 81.06 \\
    \methodvenue{LongLive}{ICLR'26} & Causal AR & 4
      & 83.01 & 83.55 & 80.85 \\
    \methodvenue{Causal Forcing}{ICML'26} & Causal AR & 4
      & 84.28 & 85.21 & 80.57 \\
    \methodvenue{Reward Forcing}{CVPR'26} & Causal AR & 4
      & 83.85 & 84.79 & 80.08 \\
    \methodvenue{Echo-Infinity}{arXiv'26} & Causal AR & 4
      & 83.73 & 84.62 & 80.17 \\

    \addlinespace[2pt]
    \textbf{Ours} & Causal AR & 4
      & \textbf{84.57} & \textbf{85.35} & \textbf{81.47} \\

    \midrule
    \multicolumn{3}{@{}l}{\textbf{LTX-based}}
      & \multicolumn{3}{r@{}}{Resolution: $768 \times 512$} \\
    \addlinespace[2pt]

    LTX-2.3 & Bidirectional & $30{\times}2$
      & 82.96 & 84.07 & 78.51 \\
    \methodvenue{OmniForcing}{ECCV'26} & Causal AR & 4
      & 80.94 & 83.39 & 71.13 \\

    \addlinespace[2pt]
    \textbf{Ours} & Causal AR & 4
      & \textbf{83.87} & \textbf{84.97} & \textbf{79.49} \\

    \bottomrule
  \end{tabular*}
  % \vspace{-5mm}
\end{table}

\begin{table}[t]
  \caption{VBench I2V results for 5-second image-to-video generation.}
  \label{tab:vbench-i2v-5s}
  \centering
  \resizebox{\linewidth}{!}{%
    \begin{tabular}{lllrrrr@{\hspace{0.8em}\vrule\hspace{0.8em}}rrr}
      \toprule
      Method & Generation & Resolution & NFE $\downarrow$
        & I2V Subject $\uparrow$ & I2V Background $\uparrow$
        & Dynamic Degree $\uparrow$ & Quality $\uparrow$
        & I2V $\uparrow$ & Total $\uparrow$ \\
      \midrule
      LTX-2.3 & Bidirectional & $768{\times}512$ & $30{\times}2$
        & 98.91 & 99.12 & 18.94 & 79.12 & 98.77 & 88.95 \\
      \textbf{Ours} & \textbf{Causal AR} & $\mathbf{768{\times}512}$ &\textbf{4}
        & \textbf{98.96} &  \textbf{99.20} & \textbf{29.84}
        & \textbf{80.18} & \textbf{98.85} & \textbf{89.51} \\
      \bottomrule
    \end{tabular}%
  }
\end{table}

\DeclareRobustCommand{\ranklegend}[2]{%
  \begingroup
  \setlength{\fboxsep}{1.2pt}%
  \colorbox{#1}{\vphantom{Ag}#2}%
  \endgroup
}

\begin{table}[t]
\caption[VBench-Long results for 30- and 60-second video generation.]{
  VBench-Long results for 30- and 60-second video generation.
  The top three scores within each duration and backbone group are
  highlighted as \ranklegend{rankfirstbg}{\textbf{1st}},
  \ranklegend{ranksecondbg}{2nd}, and
  \ranklegend{rankthirdbg}{3rd}, with the best in bold.}
  \label{tab:vbench-long}
  \centering
  \setlength{\tabcolsep}{3pt}
  \resizebox{\linewidth}{!}{%
    \begin{tabular}{llrrrrrrrrr}
    % \begin{tabular}{ll*{9}{>{\columncolor{white}[1pt][1pt]}r}}
      \toprule
      \shortstack{Method} & \shortstack{Context/Memory}
        & \shortstack{Subject\\Cons. $\uparrow$}
        & \shortstack{Background\\Cons. $\uparrow$}
        & \shortstack{Motion\\Smooth. $\uparrow$}
        & \shortstack{Dynamic\\Degree $\uparrow$}
        & \shortstack{Aesthetic\\Qual. $\uparrow$}
        & \shortstack{Imaging\\Qual. $\uparrow$}
        & \shortstack{Temporal\\Flick. $\uparrow$}
        & \shortstack{Overall\\Cons. $\uparrow$}
        & \shortstack{Average $\uparrow$} \\
      \midrule

      % ==================== 30 seconds ====================
      \rowcolor{durationgray}
      \multicolumn{11}{c}{\textbf{30 seconds}} \\
      \cmidrule(lr){1-11}
      \multicolumn{11}{l}{\textbf{WAN-based}} \\
      \addlinespace[0.2em]

      \methodvenue{Self-Forcing}{NeurIPS'25}
        & \recentctx{Recent}
        & 96.45
        & \ranksecond{96.12}
        & 98.09
        & 41.69
        & 59.07
        & 67.70
        & 97.24
        & 24.12
        & 72.56 \\

      \methodvenue{LongLive}{ICLR'26}
        & \sinkctx{Fixed Sink} + \recentctx{Recent}
        & \rankfirst{97.57}
        & \rankfirst{96.60}
        & \rankfirst{98.80}
        & 42.18
        & \ranksecond{61.63}
        & 68.74
        & 97.70
        & \rankfirst{24.84}
        & 73.51 \\

      \methodvenue{Reward Forcing}{CVPR'26}
        & \sinkctx{EMA Sink} + \recentctx{Recent}
        & 96.43
        & 95.85
        & \ranksecond{98.33}
        & \ranksecond{63.45}
        & \rankthird{60.86}
        & \rankthird{68.82}
        & 96.71
        & \ranksecond{24.83}
        & \rankthird{75.66} \\

      \methodvenue{Deep Forcing}{ICML'26}
        & \sinkctx{Deep Sink} + \memoryctx{Selected}
          + \recentctx{Recent}
        & 96.42
        & 95.82
        & 98.11
        & 51.38
        & 60.30
        & 68.10
        & 96.90
        & 24.62
        & 73.96 \\

      \methodvenue{MemRoPE}{ECCV'26}
        & \sinkctx{Fixed Sink} + \memoryctx{Dual-EMA Memory}
          + \recentctx{Recent}
        & 96.77
        & 95.80
        & 97.72
        & \rankthird{61.77}
        & 58.73
        & 66.95
        & \rankfirst{98.80}
        & 24.47
        & 75.13 \\

      \methodvenue{Echo-Infinity}{arXiv'26}
        & \sinkctx{Fixed Sink} + \memoryctx{Evolving Memory Queries}
          + \recentctx{Recent}
        & \rankthird{96.85}
        & 95.89
        & \rankthird{98.26}
        & 60.75
        & 59.81
        & \rankfirst{70.84}
        & \rankthird{98.77}
        & \rankthird{24.79}
        & \ranksecond{75.75} \\

      \textbf{Ours}
        & \sinkctx{Fixed Sink} + \memoryctx{Learnable Recurrent Memory}
          + \recentctx{Recent}
        & \ranksecond{97.13}
        & \rankthird{95.97}
        & 98.13
        & \rankfirst{65.43}
        & \rankfirst{61.80}
        & \ranksecond{69.37}
        & \ranksecond{98.78}
        & 24.67
        & \rankfirst{76.41} \\

      \midrule
      \addlinespace[0.25em]
      \multicolumn{11}{l}{\textbf{LTX-based}} \\
      \addlinespace[0.2em]

      \methodvenue{OmniForcing}{ECCV'26}
        & \sinkctx{Fixed Sink} + \recentctx{Recent}
        & \rankfirst{97.61}
        & \ranksecond{96.10}
        & \ranksecond{99.13}
        & \rankfirst{56.43}
        & \ranksecond{57.67}
        & \ranksecond{61.70}
        & \ranksecond{98.62}
        & \ranksecond{19.61}
        & \ranksecond{73.36} \\

      \textbf{Ours}
        & \sinkctx{Fixed Sink} + \memoryctx{Learnable Recurrent Memory}
          + \recentctx{Recent}
        & \ranksecond{97.37}
        & \rankfirst{97.00}
        & \rankfirst{99.25}
        & \ranksecond{47.13}
        & \rankfirst{61.21}
        & \rankfirst{63.97}
        & \rankfirst{99.42}
        & \rankfirst{24.41}
        & \rankfirst{73.72} \\

      % ==================== 60 seconds ====================
      \addlinespace[0.8em]
      \midrule
      \rowcolor{durationgray}
      \multicolumn{11}{c}{\textbf{60 seconds}} \\
      \cmidrule(lr){1-11}
      \multicolumn{11}{l}{\textbf{WAN-based}} \\
      \addlinespace[0.2em]

      \methodvenue{Self-Forcing}{NeurIPS'25}
        & \recentctx{Recent}
        & 96.38
        & \ranksecond{96.29}
        & 97.84
        & 35.51
        & 56.07
        & 65.74
        & 97.25
        & 21.84
        & 70.86 \\

      \methodvenue{LongLive}{ICLR'26}
        & \sinkctx{Fixed Sink} + \recentctx{Recent}
        & \rankfirst{97.35}
        & \rankfirst{96.43}
        & \rankfirst{98.76}
        & 42.70
        & \rankfirst{61.25}
        & \ranksecond{68.40}
        & 97.66
        & \rankfirst{25.04}
        & 73.45 \\

      \methodvenue{Reward Forcing}{CVPR'26}
        & \sinkctx{EMA Sink} + \recentctx{Recent}
        & 96.33
        & 95.73
        & \ranksecond{98.30}
        & \ranksecond{66.15}
        & \rankthird{60.10}
        & \rankthird{68.37}
        & 98.42
        & 24.66
        & \ranksecond{76.01} \\

      \methodvenue{Deep Forcing}{ICML'26}
        & \sinkctx{Deep Sink} + \memoryctx{Selected}
          + \recentctx{Recent}
        & \rankthird{96.80}
        & \rankthird{96.00}
        & \rankthird{98.28}
        & 46.01
        & 60.07
        & 67.70
        & 97.26
        & \rankthird{24.72}
        & 73.36 \\

      \methodvenue{MemRoPE}{ECCV'26}
        & \sinkctx{Fixed Sink} + \memoryctx{Dual-EMA Memory}
          + \recentctx{Recent}
        & 95.40
        & 95.18
        & 97.38
        & \rankthird{65.66}
        & 57.41
        & 66.17
        & \ranksecond{98.66}
        & 23.87
        & 74.97 \\

      \methodvenue{Echo-Infinity}{arXiv'26}
        & \sinkctx{Fixed Sink} + \memoryctx{Evolving Memory Queries}
          + \recentctx{Recent}
        & 96.75
        & 95.68
        & 98.20
        & 62.56
        & 59.16
        & \rankfirst{70.85}
        & \rankthird{98.61}
        & \ranksecond{24.84}
        & \rankthird{75.83} \\

      \textbf{Ours}
        & \sinkctx{Fixed Sink} + \memoryctx{Learnable Recurrent Memory}
          + \recentctx{Recent}
        & \ranksecond{96.88}
        & 95.87
        & 98.11
        & \rankfirst{68.34}
        & \ranksecond{60.27}
        & \rankthird{68.37}
        & \rankfirst{98.74}
        & 24.58
        & \rankfirst{76.39} \\

      \addlinespace[0.65em]
      \midrule
      \addlinespace[0.25em]
      \multicolumn{11}{l}{\textbf{LTX-based}} \\
      \addlinespace[0.2em]

      \methodvenue{OmniForcing}{ECCV'26}
        & \sinkctx{Fixed Sink} + \recentctx{Recent}
        & \rankfirst{97.96}
        & \ranksecond{96.30}
        & \ranksecond{99.08}
        & \rankfirst{54.20}
        & \ranksecond{56.73}
        & \ranksecond{61.11}
        & \ranksecond{98.56}
        & \ranksecond{17.81}
        & \ranksecond{72.72} \\

      \textbf{Ours}
        & \sinkctx{Fixed Sink} + \memoryctx{Learnable Recurrent Memory}
          + \recentctx{Recent}
        & \ranksecond{97.81}
        & \rankfirst{97.37}
        & \rankfirst{99.41}
        & \ranksecond{49.81}
        & \rankfirst{61.35}
        & \rankfirst{66.23}
        & \rankfirst{99.31}
        & \rankfirst{24.04}
        & \rankfirst{74.42} \\

      \bottomrule
    \end{tabular}%
  }
\end{table}

\section{Experiments}
\label{sec:experiments}

\subsection{Experimental Settings}

\paragraph{Implementation Details.}
We instantiate our framework on LTX-2.3-22B-Dev~\citep{hacohen2026ltx2} and Wan2.1-T2V-1.3B~\citep{wan2025wan}, with LTX-2.3-22B-Dev and Wan2.1-T2V-14B as their respective teachers. Both models use chunk-wise autoregressive generation with 16 memory tokens, one sink latent frame, and six recent latent frames. 
LTX is jointly trained on T2V and I2V. We further apply 1,000 steps of Streaming Long Tuning following LongLive. Initialization procedures and detailed training hyperparameters are provided in Appendix~\ref{sec:sup_implementation}.

\paragraph{Baselines.}
We compare against representative autoregressive video generators covering diverse historical context and memory organization strategies. For long-horizon generation, these include recent-window context (Self Forcing~\citep{huang2026selfforcing}), fixed sinks with recent context (LongLive~\citep{yang2025longlive} and OmniForcing~\citep{su2026omniforcing}), EMA-updated sinks (Reward Forcing~\citep{lu2026rewardforcing}), selective history retention (Deep Forcing~\citep{yi2025deepforcing}), dual-EMA memory (MemRoPE~\citep{kim2026memrope}), and evolving memory queries (Echo-Infinity~\citep{bian2026echoinfinity}).
These comparisons evaluate our learned recurrent memory against alternative mechanisms for retaining and updating historical information. For short-horizon generation, we additionally include the original bidirectional backbones and Causal Forcing~\citep{zhu2026causalforcing} to assess generation quality. We organize all comparisons by backbone, separating Wan-based and LTX-based models. In the LTX family, ARMem uses LTX-2.3 whereas the released OmniForcing checkpoint uses LTX-2. The bidirectional LTX-2.3 model provides a quality reference, and component ablations within LTX-2.3 provide controlled evidence for the proposed components.

\paragraph{Evaluation.}
We evaluate short- and long-horizon video generation.
For 5-second T2V, we evaluate all 16 VBench~\citep{huang2024vbench} dimensions and report quality, semantic, and total scores using the official normalization and weighting scheme.
For 5-second I2V, we report VBench-I2V~\citep{huang2025vbench++} subject and background consistency, dynamic degree, and aggregate quality, I2V, and total scores.
For long-horizon video, we generate 30- and 60-second videos using the first 128 prompts from MovieGen~\citep{polyak2024moviegen}. Following prior works~\citep{bian2026echoinfinity,cui2026-selfforcing-plusplus}, these videos were evaluated using six VBench-Long~\citep{huang2025vbench++} metrics: aesthetic quality, background consistency, dynamic degree, imaging quality, motion smoothness, and subject consistency. We also report overall consistency for video-text alignment, as in Deep Forcing~\citep{yi2025deepforcing}, and temporal flickering for stability, as in Self Gradient Forcing~\citep{zhuang2026self-SGF}.

\begin{figure}[t]
  \centering
 \includegraphics[width=\linewidth]{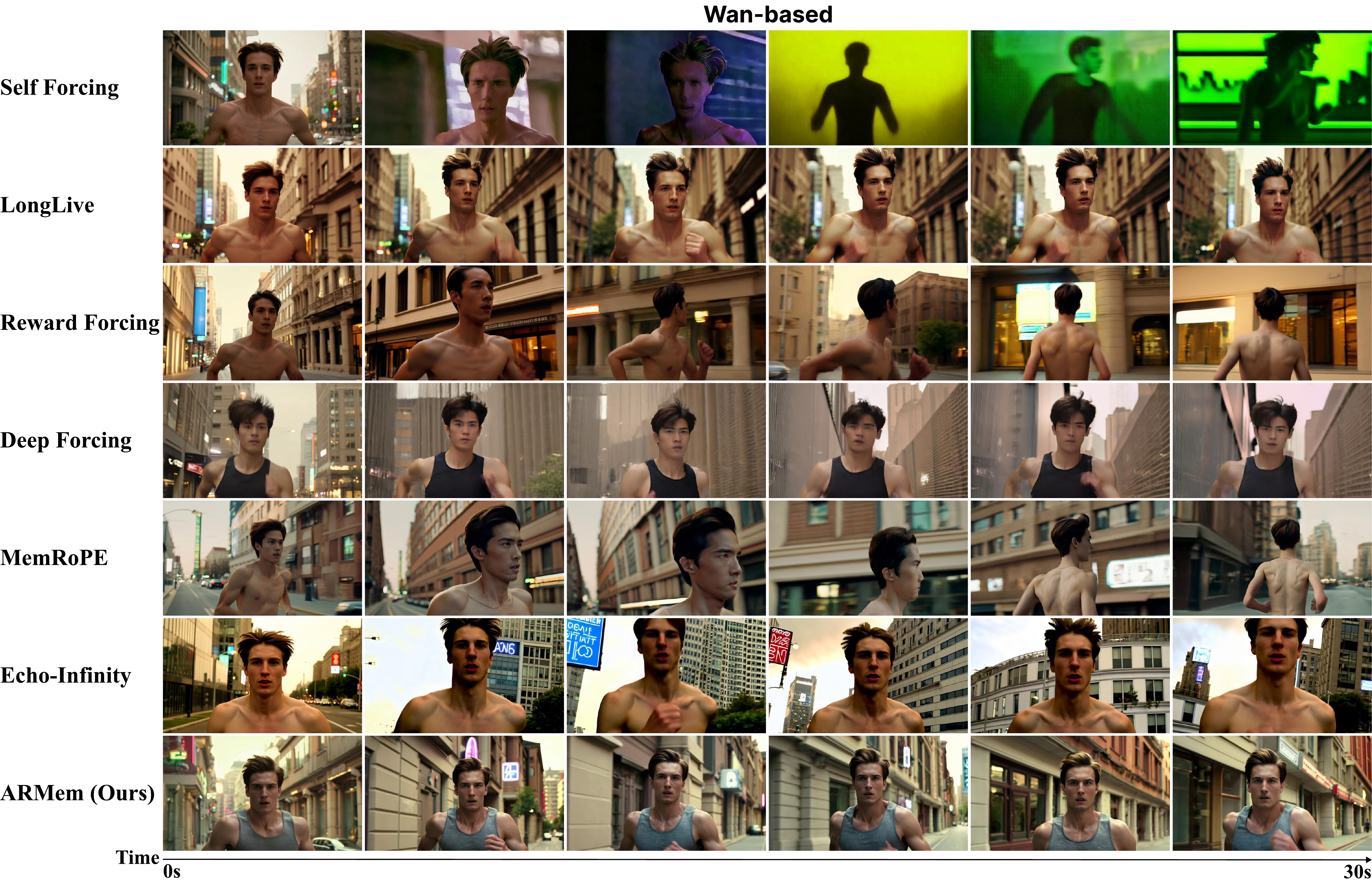}
 \vspace{-5mm}
  \caption{Qualitative comparison of ARMem with Wan-based baselines
  for long-horizon generation.}
  \label{fig:wan30s}
\end{figure}

\subsection{Main Results}
\paragraph{Short Video Generation.}
We first evaluate ARMem on 5-second text-to-video and image-to-video generation.
As shown in Tab.~\ref{tab:vbench-5s}, ARMem achieves the highest total, quality, and semantic scores within both backbone groups using only four denoising steps, outperforming both the bidirectional backbones and existing autoregressive baselines.
On Wan2.1, it achieves a total score of 84.57; on LTX-2.3, it surpasses OmniForcing by 2.93 points in total score and 8.36 points in semantic score.
For image-to-video generation (Tab.~\ref{tab:vbench-i2v-5s}), ARMem improves both quality and total scores over the bidirectional teacher. Notably, dynamic degree increases from 18.94 to 29.84, while subject and background consistency with the input image also improves slightly.
These results demonstrate strong short-video quality and conditional alignment under efficient causal generation. Fig.~\ref{fig:sup-vbench-radar} presents the per-dimension VBench results, complementing the aggregate scores, and additional qualitative comparisons are provided in the Appendix.

\begin{figure}[t]
  \centering
 \includegraphics[width=\linewidth]{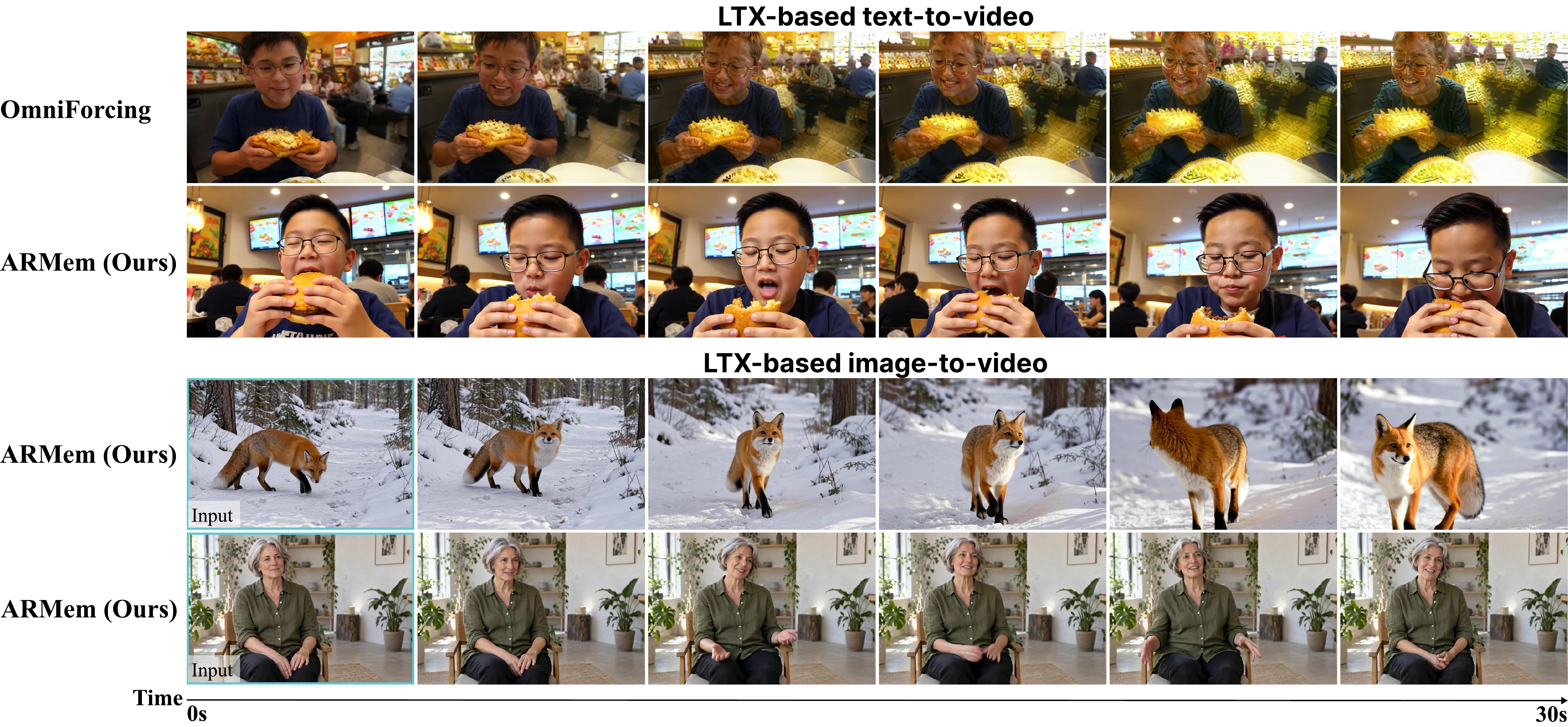}
 % \vspace{-5mm}
  \caption{Qualitative comparison of ARMem with LTX-based baselines
  for long-horizon generation.}
  \label{fig:ltx30s}
  \vspace{-5mm}
\end{figure}

\paragraph{Long-Horizon Video Generation.}
Tab.~\ref{tab:vbench-long} reports results for 30- and 60-second generation, where ARMem achieves the highest average score within both backbone groups at both horizons. On Wan2.1, its average score remains nearly unchanged as the duration doubles (76.41 vs.\ 76.39), with the highest dynamic degree on both horizons and competitive consistency and visual quality. On LTX-2.3, it outperforms OmniForcing in six of eight metrics on both horizons, with greater gains in imaging quality and overall consistency at 60 seconds.
The qualitative results in Fig.~\ref{fig:wan30s} and Fig.~\ref{fig:ltx30s} illustrate the ability of ARMem to preserve visual coherence over extended generation. The baseline outputs exhibit color drift, identity drift, and structural degradation as generation progresses, whereas ARMem maintains a more consistent subject appearance and scene structure. The image-to-video results also show sustained fidelity to the conditioning image.

\paragraph{User Study.}
\begin{wrapfigure}{r}{0.48\textwidth}
    \centering
    \vspace{-5mm}
    \includegraphics[width=\linewidth]{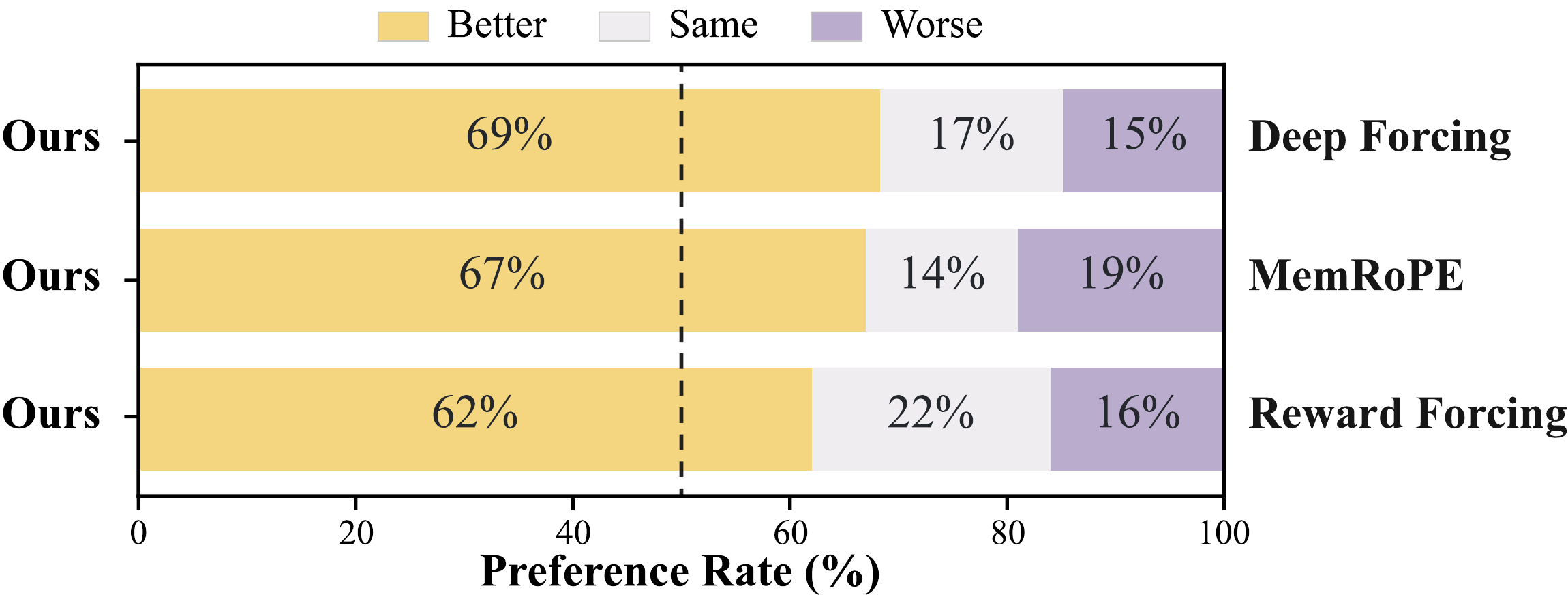}
    \vspace{-7mm}
    \caption{User preference for ARMem.}
    \label{fig:user-preference}
    % \vspace{-10pt}
\end{wrapfigure}
We conduct a pairwise user study on 30-second videos generated from 20 prompts sampled from MovieGen~\citep{polyak2024moviegen}, comparing ARMem with three baselines initialized from the same Self Forcing checkpoint. Participants indicate their preference based on visual quality, temporal consistency, and text alignment, with a no-preference option. Fig.~\ref{fig:user-preference} shows a consistent preference for ARMem.

\begin{table}[t]
  \centering
  \begin{minipage}[t]{0.49\linewidth}
  \vspace{0pt}
  \caption{Ablation study of the proposed components for 5-second and 30-second (\(6\times\) the training horizon)
  video generation.}
  \label{tab:ablation-components}
  \centering
  \setlength{\tabcolsep}{3pt}
  \resizebox{\linewidth}{!}{%
  \begin{tabular}{lrrr@{\hspace{0.8em}}rr}
    \toprule
    & \multicolumn{3}{c}{\textbf{5s}}
      & \multicolumn{2}{c}{\textbf{30s}} \\
    \cmidrule(lr){2-4} \cmidrule(lr){5-6}
    Variant & Total $\uparrow$ & Quality $\uparrow$ & Semantic $\uparrow$
      & Quality $\uparrow$ & Overall $\uparrow$ \\
    \midrule
    w/o Memory      & 83.24 & 84.75 & 77.18 & \textbf{82.24} & 24.14 \\
    w/o W/R LoRA & 83.09 & 84.22 & 78.58 & 81.94 & 24.49 \\
    w/o Readout Sup. & 82.91 & 83.85 & \textbf{79.15} & 81.62 & 24.56 \\
    \textbf{Full}   & \textbf{83.71} & \textbf{84.88} & 79.03 &82.14 &\textbf{ 24.79}\\
    \bottomrule
  \end{tabular}%
  }
  \end{minipage}\hfill
  \begin{minipage}[t]{0.49\linewidth}
  \vspace{0pt}
  \caption{Ablation study on the number of memory tokens for 5-second and 30-second (\(6\times\) the training horizon)
  video generation.}
  \label{tab:ablation-memory-tokens}
  \centering
  \setlength{\tabcolsep}{3pt}
  \resizebox{\linewidth}{!}{%
  \begin{tabular}{crrr@{\hspace{0.8em}}rr}
    \toprule
    & \multicolumn{3}{c}{\textbf{5s}}
      & \multicolumn{2}{c}{\textbf{30s}} \\
    \cmidrule(lr){2-4} \cmidrule(lr){5-6}
    \# Memory Tokens & Total $\uparrow$ & Quality $\uparrow$ & Semantic $\uparrow$
      & Quality $\uparrow$ & Overall $\uparrow$ \\
    \midrule
     4 & 83.13 & 84.31 & 78.39 & 82.10 & 24.71 \\
     8 & 83.27 & 84.40 & 78.75 & 82.23 & 24.34 \\
    16 & \textbf{83.71} & \textbf{84.88} & 79.03 & 82.14 &\textbf{24.79} \\
    32 & 83.30 & 84.25  & \textbf{79.52}& \textbf{82.34} & 24.76 \\
    \bottomrule
  \end{tabular}%
  }
  \end{minipage}
\end{table}

\begin{table}[t]
    \centering
    \vspace{-2mm}
    \begin{adjustbox}{scale=0.85}
        \begin{tabular}{lccccc}
            \toprule
            & \multicolumn{3}{c}{5s} & \multicolumn{2}{c}{30s} \\
            \cmidrule(lr){2-4} \cmidrule(lr){5-6}
            Variant & Total \(\uparrow\) & Quality \(\uparrow\) & Semantic \(\uparrow\) & Quality \(\uparrow\) & Overall \(\uparrow\) \\
            \midrule
            Shared LoRA & 84.12 & 84.93 & 80.87 & 83.10 & 23.58 \\
            Dual-LoRA & \textbf{84.94} & \textbf{85.58} & \textbf{82.36} & \textbf{83.57} & \textbf{24.40} \\
            \bottomrule
        \end{tabular}
    \end{adjustbox}
    \vspace{-3mm}
    \caption{Parameter-matched comparison on Wan. Both have the same total number of trainable parameters.}
    \label{tab:parameter_matched_lora}
\end{table}

\subsection{Ablation Studies}
We ablate key ARMem designs on LTX, training all variants without Streaming Long Tuning. We evaluate generation at 5 and 30 seconds. For 30-second evaluation, Quality aggregates seven VBench-Long metrics, and overall consistency measures video-text alignment.

\paragraph{Effect of Individual Components.}
Tab.~\ref{tab:ablation-components} compares the full model with three variants: without memory tokens, without read/write LoRA adapters, and without historical readout supervision. Removing memory tokens causes the largest declines in the 5-second semantic score (from 79.03 to 77.18) and 30-second overall consistency.
This suggests that evolving memory provides critical long-range semantic preservation beyond the sink and recent context. Removing W/R LoRA degrades every reported metric, indicating that task-specific adaptation helps mitigate interference between memory evolution and video generation. Lastly, explicit historical readout supervision encourages memory to retain information relevant to long-term consistency, better supporting continued generation and improving quality at both horizons.

\paragraph{Effect of Memory Capacity.}
We further study the effect of memory size in Tab.~\ref{tab:ablation-memory-tokens}.
Increasing memory capacity improves semantic performance, with short-video quality also improving from 4 to 16 tokens. Further expanding to 32 tokens slightly reduces 5-second quality while improving 30-second quality.
Meanwhile, the 16- and 32-token configurations achieve comparable 30-second overall consistency. We therefore adopt 16 tokens as a compact memory configuration that supports continued generation while maintaining competitive performance at both horizons.

\textbf{Parameter-Matched Adaptation.}
We compare Dual-LoRA with a shared LoRA matched in total trainable parameters on Wan.
As shown in Table~\ref{tab:parameter_matched_lora}, Dual-LoRA improves all five metrics, supporting the benefit of task-specific adaptation under the same parameter budget.

%% file: sec/5_conclusion.tex
\section{Conclusion}
\label{sec:conclusion}

We presented ARMem, which models long-term memory as an autoregressive latent state that evolves jointly with video generation. Our framework integrates video synthesis and memory updating within a shared diffusion transformer. Dual-LoRA Self-Attention separates parameter adaptations for the two tasks, while historical readout supervision encourages persistent information to remain recoverable as memory evolves. Experiments on LTX and Wan demonstrate improved temporal consistency and long-horizon generation quality under bounded memory constraints. These results demonstrate the effectiveness of evolving memory and offer a new perspective on long-horizon video generation: a shift from post-hoc history preservation to online memory evolution.

%% file: sec/appendix.tex
\clearpage
% \section{Appendix}
\section{Related Works}

\subsection{From Bidirectional to Autoregressive Video Diffusion}

Bidirectional video diffusion models~\citep{peebles2023scalable-dit,hacohen2024ltx,yang2025cogvideox,wan2025wan,hacohen2026ltx2} have demonstrated remarkable generation quality by letting all frames jointly attend to each other during denoising. While this design enables strong spatio-temporal modeling, it requires access to the entire video sequence and incurs substantial computational cost, making it unsuitable for real-time streaming and interactive generation. To address this limitation, recent studies~\citep{yin2025slow-causvid,huang2026selfforcing,zhu2026causalforcing,liu2026rollingforcing} have converted bidirectional video diffusion models into causal autoregressive (AR) generators and accelerated them with DMD-based distillation~\citep{yin2024improved-dmd2,chen2026dataforcing,yin2024onedmd}, generating future frames or chunks conditioned on previously synthesized content.

CausVid~\citep{yin2025slow-causvid} first demonstrates that a powerful bidirectional video diffusion model can be distilled into a causal generator, enabling real-time chunk-wise video synthesis. Self-Forcing~\citep{huang2026selfforcing} further identifies the train–test discrepancy in Diffusion Forcing~\citep{chen2024diffusionforcing}, where training relies on ground-truth histories while inference depends on self-generated content, and introduces self-rollout training to better align training and inference distributions. Causal Forcing~\citep{zhu2026causalforcing} and Causal Forcing++~\citep{zhao2026causalforcingplusplus} further investigate causal distillation by improving causal teacher construction and initialization strategies. Beyond distribution alignment, Self Gradient Forcing~\citep{zhuang2026self-SGF} analyzes the optimization dynamics of autoregressive training and reveals the importance of properly supervising historical state updates during self-generated rollouts. Despite these advances, current autoregressive video models primarily establish the capability of efficient streaming generation. Extending them from seconds to minute- or hour-scale horizons raises a key challenge: how to maintain a compact memory that preserves persistent information while adapting to evolving content as generation unfolds.

\subsection{Memory Management in Long-Horizon Autoregressive Generation}

As autoregressive video generation scales to longer horizons, maintaining historical context under limited memory becomes increasingly challenging. LongLive~\citep{yang2025longlive} introduces a sink-and-window strategy, where persistent early-frame sinks provide stable global references and a FIFO recent window maintains local temporal continuity. However, tokens evicted from the recent window usually contain valuable long-range information. Subsequent works address this limitation from two perspectives: selection and compression. Selection-based methods~\citep{ji2025memflow,chen2026contextforcing,yi2025deepforcing,zhao2026relaxforcing,yang2026anchorforcing,mao2026packforcing} aim to retain informative historical KVs beyond the recent window. For example, Deep Forcing~\citep{yi2025deepforcing} preserves historical tokens based on their contribution to attention computation, while Relaxed Forcing~\citep{zhao2026relaxforcing} selects complementary historical frames that align with sink tokens while reducing redundancy with recent context. Compression-based methods~\citep{zhu2025memorize-MAG,jiang2026lovic,bian2026echoinfinity,zhang2026framepack,zhang2025tinyhistory} instead summarize evicted history into compact representations. For instance, Echo-Infinity~\citep{bian2026echoinfinity} compresses discarded history through learnable query-based aggregation.

While these methods improve the utilization of historical context, they still rely on static historical representations, which may limit scene evolution and motion dynamics. Recent works therefore explore dynamic memory mechanisms that update memory over time. Reward Forcing~\citep{lu2026rewardforcing} updates sink tokens by incorporating evicted history through exponential moving averages, whereas MemRoPE~\citep{kim2026memrope} retains fixed sink tokens and compresses evicted history into separate long- and short-term memory tokens via dual-rate EMA. DySink~\citep{ye2026dysink} further introduces dynamic sink retrieval to adapt memory anchors during generation. AdaState~\citep{dalva2026adastate} takes a further step by introducing a recurrent latent anchor that evolves during denoising, demonstrating the potential of learned latent memory states for long-horizon generation.

Instead of relying on external memory update rules or separate memory modules, our framework learns memory transition directly within the diffusion transformer, enabling autoregressive memory evolution alongside video generation.

\section{Implementation Details}
\label{sec:sup_implementation}

\paragraph{Backbones and Initialization.}
We instantiate ARMem on LTX-2.3-22B-Dev~\citep{hacohen2026ltx2} and Wan2.1-T2V-1.3B~\citep{wan2025wan}, using LTX-2.3-22B-Dev and Wan2.1-T2V-14B as their respective teachers.
For Wan, we initialize the student from the ODE initialization checkpoint released by Self Forcing~\citep{huang2026selfforcing}.
For LTX, we obtain a multi-step autoregressive initialization through 2,000 steps of teacher forcing followed by 2,000 steps of resampling forcing~\citep{guo2026end-resamplingforcing}.

\paragraph{Chunking and Memory Configuration.}
Both backbones use chunk-wise autoregressive generation with 16 memory tokens, one sink latent frame, and six recent latent frames.
Wan uses three latent frames per chunk, following the chunking convention of prior forcing-based methods~\citep{huang2026selfforcing,yang2025longlive}.
For LTX, we follow OmniForcing~\citep{su2026omniforcing} and use four latent frames in the first chunk and three in each subsequent chunk, yielding a $4$--$3$--$3$--$3$--$3$ partition for a 5-second clip. The memory state is carried forward across chunks to provide historical information alongside the sink and recent context. 

\paragraph{Training Hyperparameters.}
For LTX, the student and fake-score model both use a learning rate of $2\times10^{-5}$.
For Wan, their learning rates are $2\times10^{-6}$ and $4\times10^{-7}$, respectively.
The read and write LoRA adapters use a learning rate of $10^{-4}$ for both backbones.
We set the historical readout loss weight to $0.2$.
% For LTX, we first perform 300 warm-up steps using only text-to-video generation, followed by joint text-to-video and image-to-video training with a task sampling ratio of $0.7{:}0.3$. We use the filtered and LLM-extended VidProM~\citep{wang2024vidprom} prompt set released by Self Forcing~\citep{huang2026selfforcing} as training prompts, containing approximately 250k prompts. \textcolor{rebuttalcolor}{READ and WRITE each use rank-32 LoRA on the self-attention Q/K/V/O projections. Video and readout
% queries share the READ adapter, while live-memory queries use WRITE. Each branch computes its own K/V projections for all source tokens permitted by the attention mask. Consequently, video tokens attended to by WRITE queries also use WRITE K/V projections.}

\paragraph{LoRA Configuration and Routing.}
READ and WRITE each use rank-32 LoRA on the self-attention Q/K/V/O
projections. Video and readout queries share READ, while live-memory
queries use WRITE. Each branch computes its own K/V projections for
all source tokens permitted by the attention mask. Thus, video tokens
attended to by live-memory queries also use WRITE K/V projections.

\section{Evaluation Details}

\paragraph{Baseline Configurations.}

We use the official implementations and released checkpoints of the baselines, and organize comparisons by backbone.
Wan-based methods use Wan2.1-T2V-1.3B; our LTX model uses LTX-2.3.
MemRoPE~\citep{kim2026memrope} uses its Self-Forcing-checkpoint configuration.
OmniForcing~\citep{su2026omniforcing} uses the released five-second causal checkpoint based on LTX-2.
For long-horizon evaluation, we extend its autoregressive rollout using a rolling KV cache with the same five-second context budget of 16 video latent frames and 126 audio latent tokens.
Distilled autoregressive models use four denoising steps with their respective noise schedules.
The original Wan backbone uses 50-step UniPC sampling with shift 8 and guidance scale 6; the original LTX-2.3 backbone uses 30 steps and guidance scale 3, with STG and guidance rescaling disabled.

\paragraph{Short-Video Evaluation.}
For five-second T2V generation, we use the extended VBench prompts released with prior work~\citep{huang2026selfforcing}, shared across methods, and generate five samples per unique prompt with replica seeds.
The 946-entry list contains 944 unique prompts, yielding 4,720 videos per model.
Wan-based models generate 81 frames at $832\times480$ and 16 fps; LTX-based models generate 121 frames at $768\times512$ and 24 fps.
We evaluate all 16 VBench~\citep{huang2024vbench} dimensions using the official benchmark metadata, normalization, and weighting to compute quality, semantic, and total scores. The complete per-dimension results are provided in the following section.
For I2V, we use 355 official VBench-I2V~\citep{huang2025vbench++} image--prompt pairs and generate five samples per pair.
Images are cropped to $3{:}2$ using the official cropping tool, with the same references used for scoring.
We report image--video subject and background consistency, dynamic degree, quality, I2V, and total scores.

\paragraph{Long-Video Evaluation.}
We use the first 128 MovieGen~\citep{polyak2024moviegen} prompts in their original order, adopting the extended prompts released with prior work~\citep{huang2026selfforcing} for all methods.
We generate five samples per prompt at both 30- and 60-second horizons, yielding 640 videos per model per horizon, with the same resolutions, frame rates, and replica seeds as above. At these nominal horizons, Wan baselines produce 477/957 frames, our Wan model produces 481/961 frames, and LTX-based models produce 721/1,441 frames. Following prior work~\citep{bian2026echoinfinity,cui2026-selfforcing-plusplus}, we report six VBench-Long~\citep{huang2025vbench++} metrics: aesthetic quality, background consistency, dynamic degree, imaging quality, motion smoothness, and subject consistency.
We additionally report overall consistency to assess video--text alignment, following Deep Forcing~\citep{yi2025deepforcing}, and temporal flickering to assess temporal stability, following Self Gradient Forcing~\citep{zhuang2026self-SGF}.

\section{Additional Results}

\begin{figure}[ht]
  \centering
  \includegraphics[width=\linewidth]{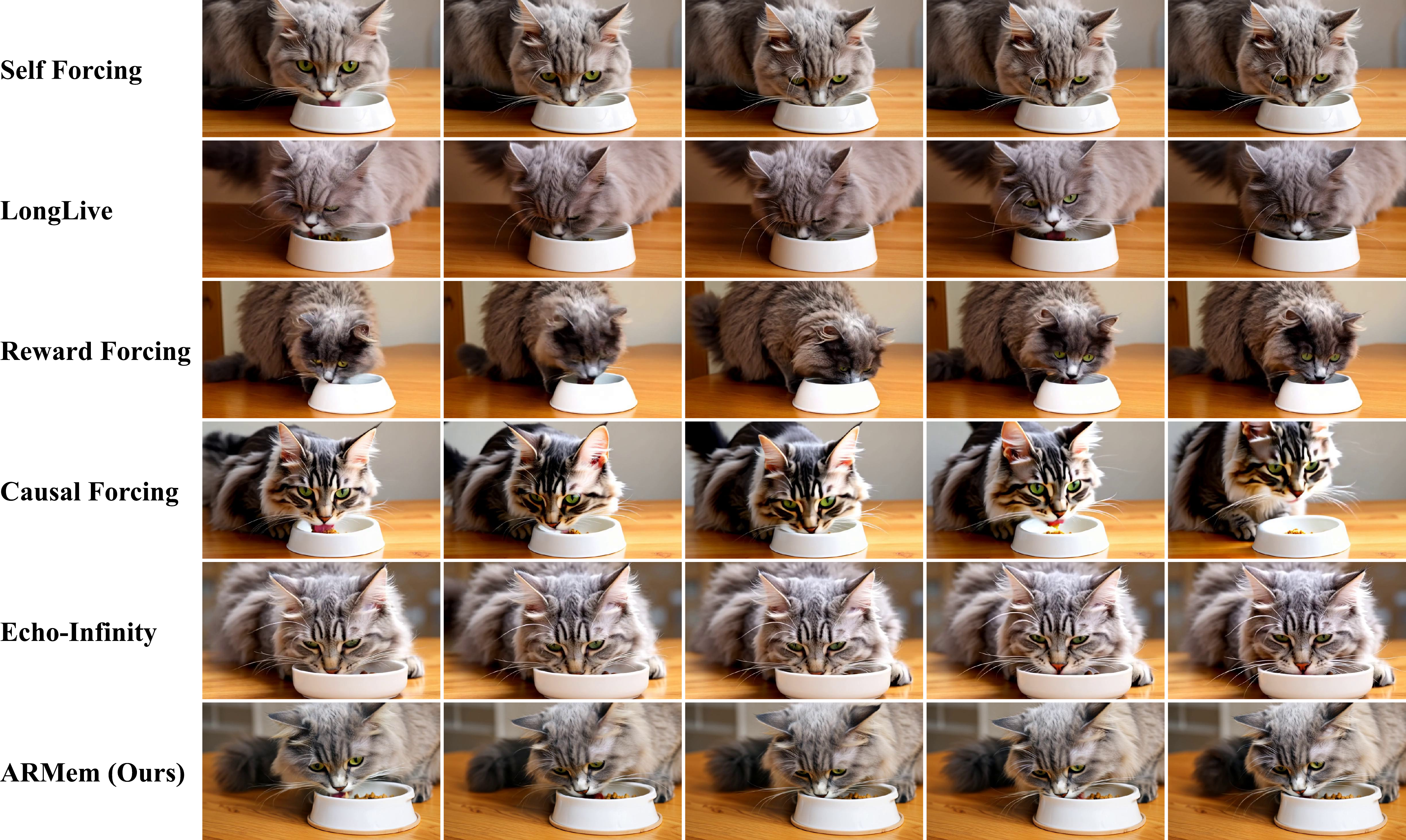}
  \caption{Qualitative comparison of ARMem with wan-based baselines for 5-second generation.}
  \label{fig:sup-wan-5s}
\end{figure}

\begin{figure}[ht]
  \centering
  \includegraphics[width=\linewidth]{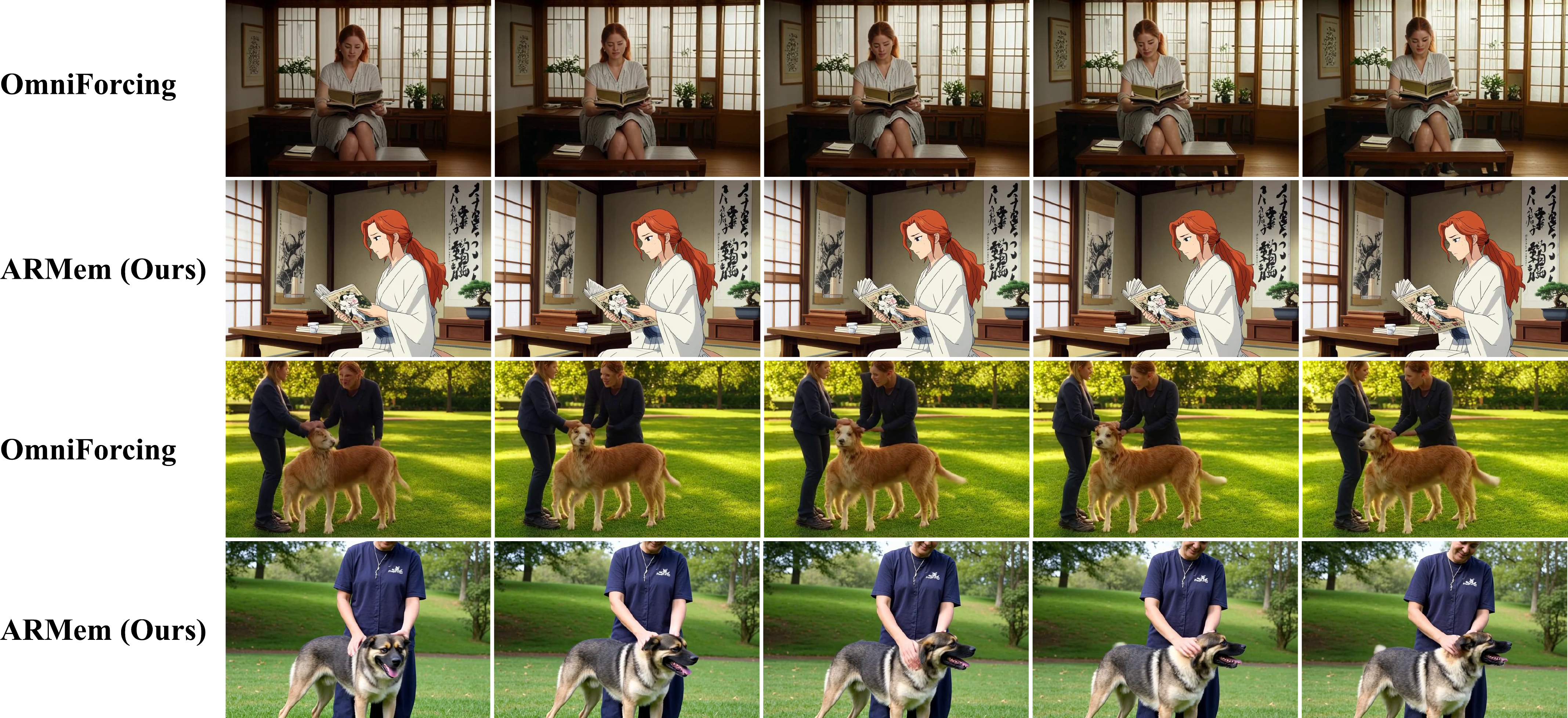}
  \caption{Qualitative comparison of ARMem with LTX-based baselines for 5-second generation.}
  \label{fig:sup-ltx-5s}
\end{figure}

\paragraph{Five-Second Text-to-Video Generation.}
Fig.~\ref{fig:sup-vbench-radar} presents the per-dimension VBench results for both LTX-based and Wan-based comparisons, complementing the aggregate scores in the main paper.
The seven quality dimensions and nine semantic dimensions provide a detailed breakdown of visual quality, temporal consistency, and adherence to the text prompt.
Fig.~\ref{fig:sup-wan-5s} and Fig.~\ref{fig:sup-ltx-5s} further provide qualitative comparisons with the corresponding baselines.

% \begin{figure}[ht]
%   \centering
%   \includegraphics[width=\linewidth]{appendix_imgs/vbench5s.pdf}
%   \caption{Per-dimension VBench comparison on 5-second text-to-video generation. From left to right, the radar plots show seven quality dimensions and nine semantic dimensions for the LTX-based and Wan-based comparisons, respectively.}
%   \label{fig:sup-vbench-radar}
% \end{figure}

\begin{figure}[ht]
  \centering
  \includegraphics[width=0.58\linewidth]{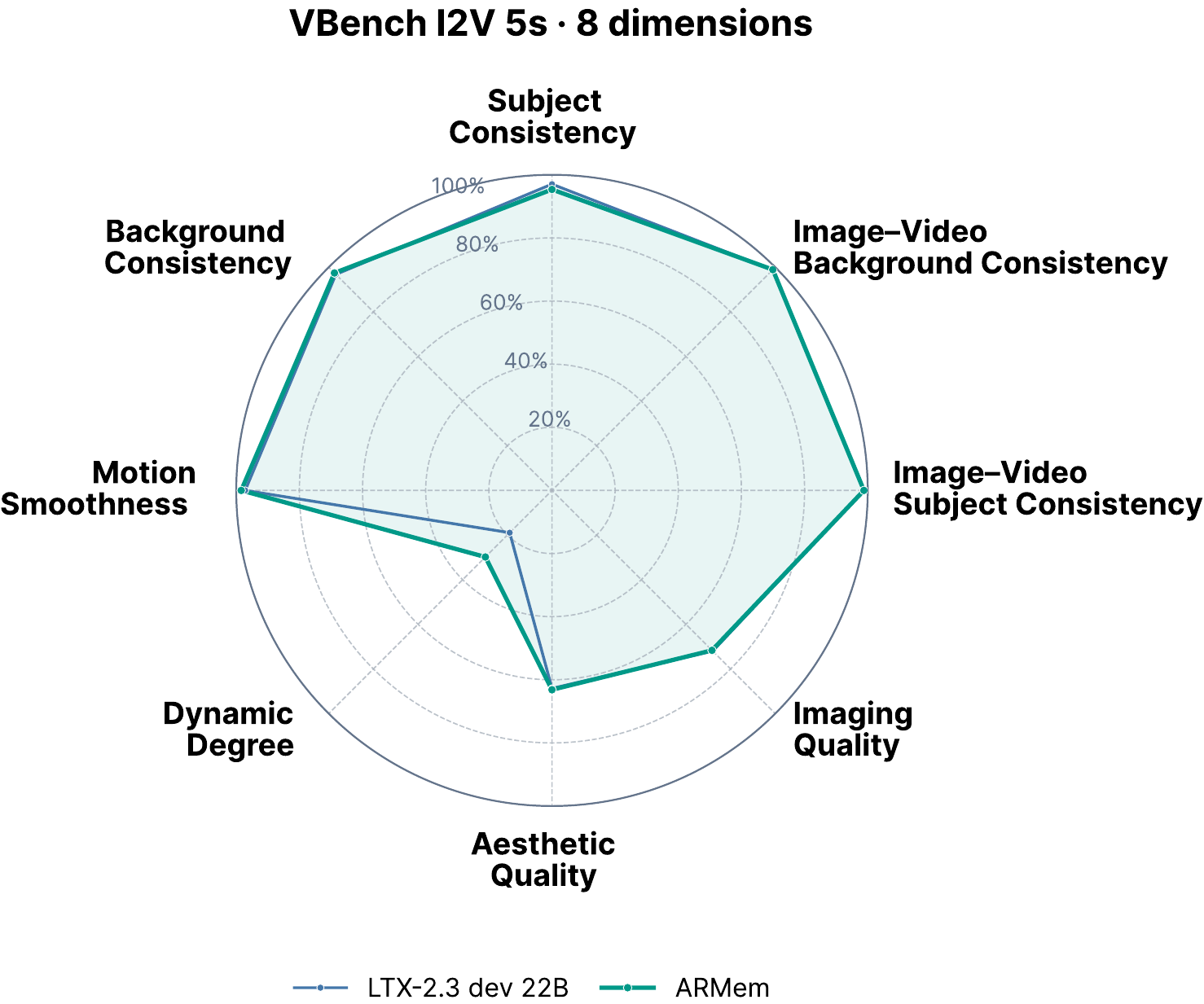}
  \caption{Per-dimension VBench-I2V comparison between ARMem and LTX-2.3 on 5-second image-to-video generation. We report the eight dimensions of the AAD-1~\citep{li2026aad1} evaluation setting: six video-quality dimensions and two image–video consistency dimensions, excluding camera motion.}
  \label{fig:sup-vbenchi2v-radar}
\end{figure}

\begin{figure}[ht]
  \centering
  \includegraphics[width=\linewidth]{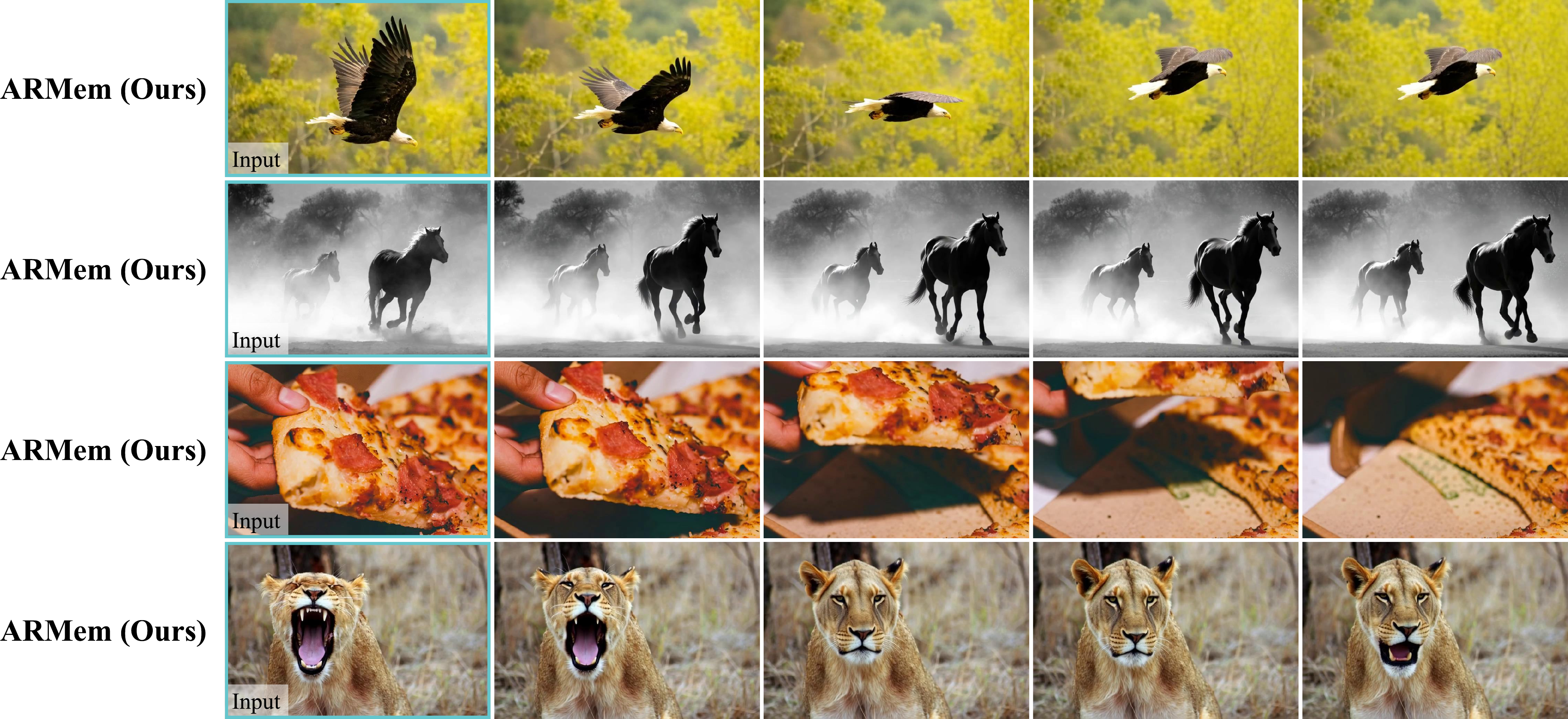}
  \caption{Image-to-video generation results of ARMem on Vbench-I2V. The first column is the image condition input.}
  \label{fig:sup-i2v-5s}
\end{figure}

\paragraph{Five-Second Image-to-Video Generation.}
Figure~\ref{fig:sup-vbenchi2v-radar} compares ARMem with LTX-2.3 across six video-quality dimensions and two image--video consistency dimensions, following the evaluation setting of AAD-1~\citep{li2026aad1}.
These results complement the aggregate scores by separately assessing the quality of the generated videos and their fidelity to the conditioning images.
Figure~\ref{fig:sup-i2v-5s} provides qualitative examples, with each conditioning image followed by frames from the generated video.

\begin{figure}[ht]
  \centering
  \includegraphics[width=\linewidth]{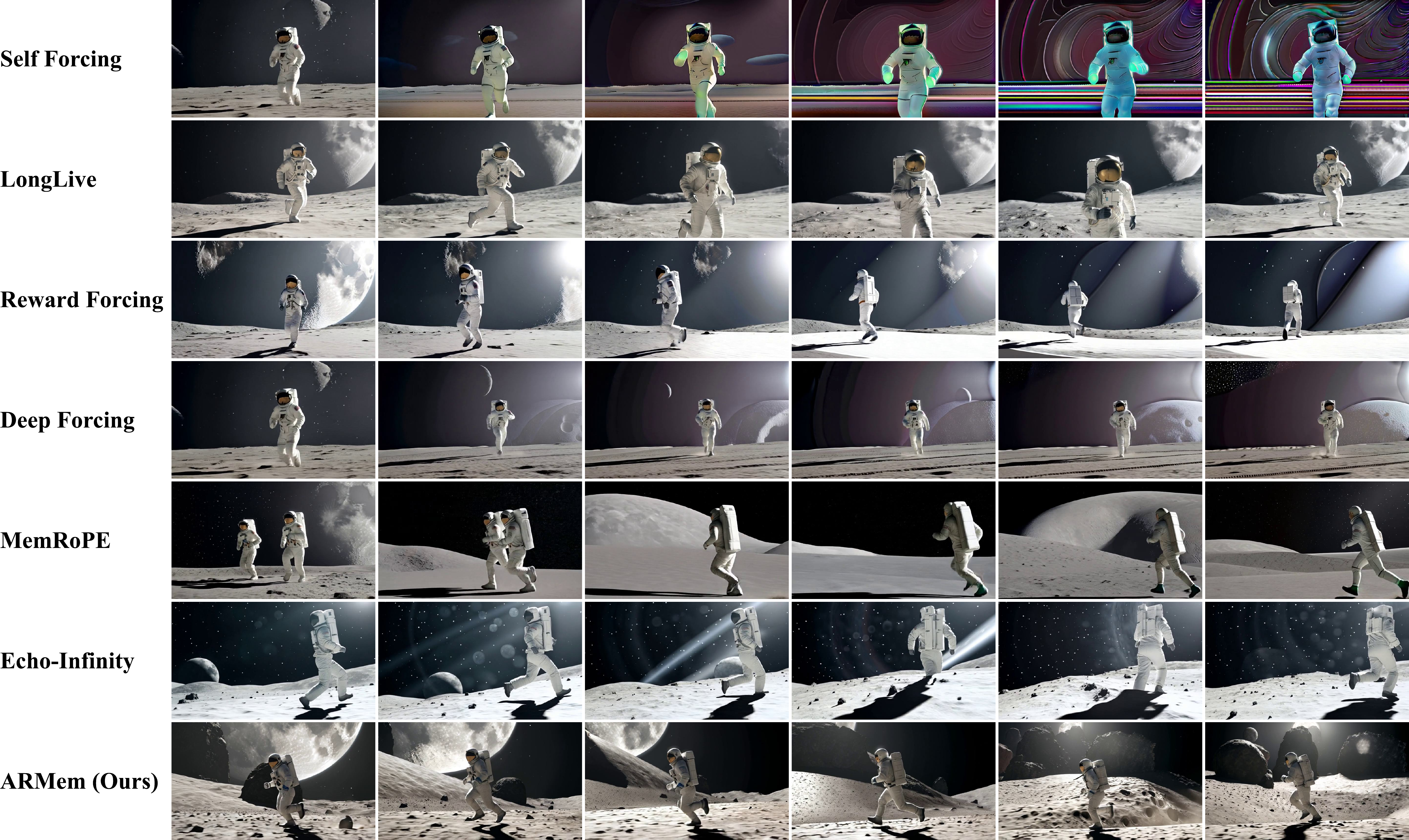}
  \caption{Qualitative comparison of ARMem with Wan-based baselines for 60-second text-to-video generation.}
  \label{fig:sup-60s}
\end{figure}

\paragraph{Long-Horizon Generation.}
Fig.~\ref{fig:sup-60s} presents additional qualitative comparisons with Wan-based baselines for 60-second text-to-video generation.
The sampled frames illustrate how subject appearance, scene content, and visual quality evolve over extended generation, complementing the VBench-Long results reported in the main paper.

\section{User Study Details}
We conduct a pairwise user study using 20 prompts sampled from MovieGen~\citep{polyak2024moviegen}, comparing ARMem with three baselines built on Self Forcing~\citep{huang2026selfforcing}. For each prompt, the video generated by ARMem is paired with the corresponding video from each baseline, yielding $3 \times 20 = 60$ video pairs.
We recruit 15 participants, each of whom evaluates all 60 pairs, resulting in 900 pairwise judgments in total. 
Participants are asked to indicate their overall preference based on visual quality and overall consistency. Method identities are hidden, and both the presentation order of the pairs and the left--right placement of the videos are randomized independently for each participant.
For each pair, they can prefer either video or indicate that the two are of similar quality. 